\documentclass[11pt,letterpaper]{article}
\pdfoutput=1
\usepackage{reportstyle}
\usepackage{frontbenchmark}

\newcommand{\projectname}{ModuleFit}
\newcommand{\reporttitle}{Preserving Module Composition\texorpdfstring{\\}{ }in Model Merge}
\title{\projectname: \reporttitle}
\author{Ziheng Peng\textsuperscript{1,2},\enspace
        Yan Hong\textsuperscript{1},\enspace
        Jun Lan\textsuperscript{1},\enspace
        Huijia Zhu\textsuperscript{1},\enspace
        Weiqiang Wang\textsuperscript{1},\enspace
        Xiting Wang\textsuperscript{2}}
\affiliation{%
  \textsuperscript{1}Ant Group\qquad
  \textsuperscript{2}Renmin University of China}
\date{\textcolor{CoverInk}{\textbf{Preprint}}\enspace\textperiodcentered\enspace\reportmonth}
\hypersetup{pdftitle={\projectname: \reporttitle},
  pdfauthor={Ziheng Peng, Yan Hong, Jun Lan, Huijia Zhu, Weiqiang Wang, Xiting Wang}}

\begin{document}
\begin{reportfront}{Abstract}
  \begin{abstract}
Model merging combines fine-tuned experts into a single model without joint
retraining. However, existing merging methods still fall well short of the
experts they combine and remain less competitive than training-based
integration such as multi-teacher on-policy distillation (MOPD). We find that
the composition of modules within each decoder layer is critical: resetting
one projection of an expert to its base weights barely changes its scores,
whereas resetting a whole component causes a huge drop.
We therefore propose \textbf{\projectname}, which merges layer by layer: it
fits each linear projection in closed form, then the attention and
feed-forward components in turn, and finally the full decoder block, using 256
unlabeled prompts with self-generated expert responses under a two-class
expected-energy objective. On Qwen3.5-9B, \projectname{} reaches 99.4\% of the
specialists' average while retaining 97.2\% of the base model's general
capability (96.8\% and 96.3\% on Gemma-4-12B-IT). We also open-source
\textbf{MergeBench-VL}, a merging benchmark of six multimodal experts built on both
Qwen3.5-9B and Gemma-4-12B-IT.

    \reportlinks{%
      \hyperref[sec:method]{\reportbutton{\methodicon}{Method}}\hspace{5.5pt}%
      \hyperref[sec:experts]{\reportbutton{\bookicon}{Experts}}\hspace{5.5pt}%
      \hyperref[sec:experiments]{\reportbutton{\resultsicon}{Results}}\hspace{5.5pt}%
      \reporthfbutton{MergeBench-VL}{https://huggingface.co/inclusionAI/MergeBench-VL}\hspace{5.5pt}%
      \reportdualbutton{Uni-merge}{https://github.com/inclusionAI/Uni-merge}{https://huggingface.co/collections/inclusionAI/uni-merge}}
    \reportcontact{\mailicon\enspace\textbf{Correspondence:} Jun Lan
      \href{mailto:yelan.lj@antgroup.com}{\textless yelan.lj@antgroup.com\textgreater}}
  \end{abstract}

  \frontbenchmarkplot[.38\textheight]{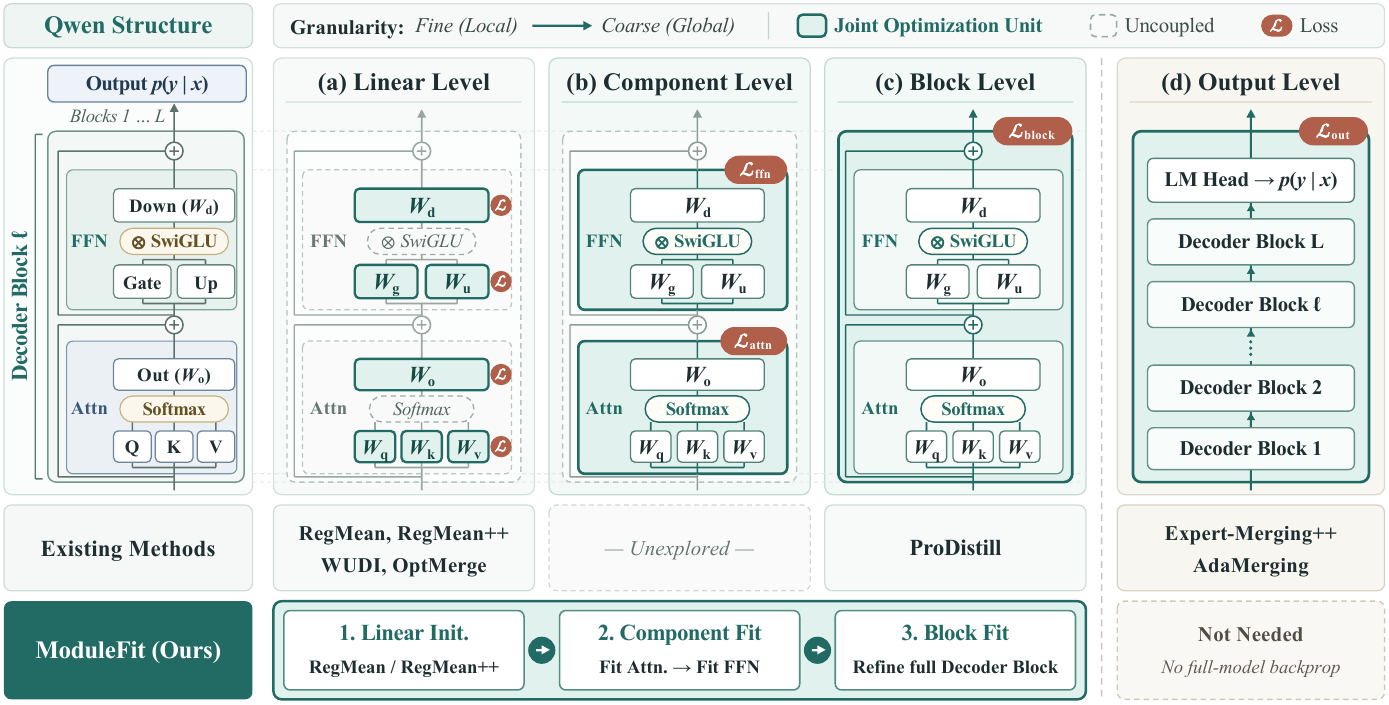}{%
    \textbf{ModuleFit} fits each decoder layer at three granularities in turn:
    individual linear projections in closed form, then attention followed by the
    feed-forward network, and finally the full block. Prior optimization-based
    merging methods each fit only one of these granularities, from single linear
    maps to the full model output.}
\end{reportfront}

\section{Introduction}
\label{sec:intro}

Specialist fine-tuning reliably improves a vision-language model on one
domain, but serving one model per domain is costly, and joint multi-task
training needs every dataset at once. Model merging combines expert
weights after training, either with fixed rules on weights or task
vectors~\citep{wortsman2022model,ilharco2022editing,Yadav2023TIESMergingRI}
or by fitting merged weights to expert behavior, one linear
map~\citep{jin2022dataless,nguyen2025regmean++,cheng2025whoever} or one
block~\citep{xu2025scalable} at a time.

These methods still leave a clear gap to the experts they combine. Training-based
integration such as multi-teacher on-policy distillation
(MOPD)~\citep{ma2026mopd} narrows this gap, but it requires student rollouts
and teacher supervision. Closing it without training
requires understanding what merging loses.

\begin{figure}[H]
  \centering
  \includegraphics[width=0.56\linewidth]{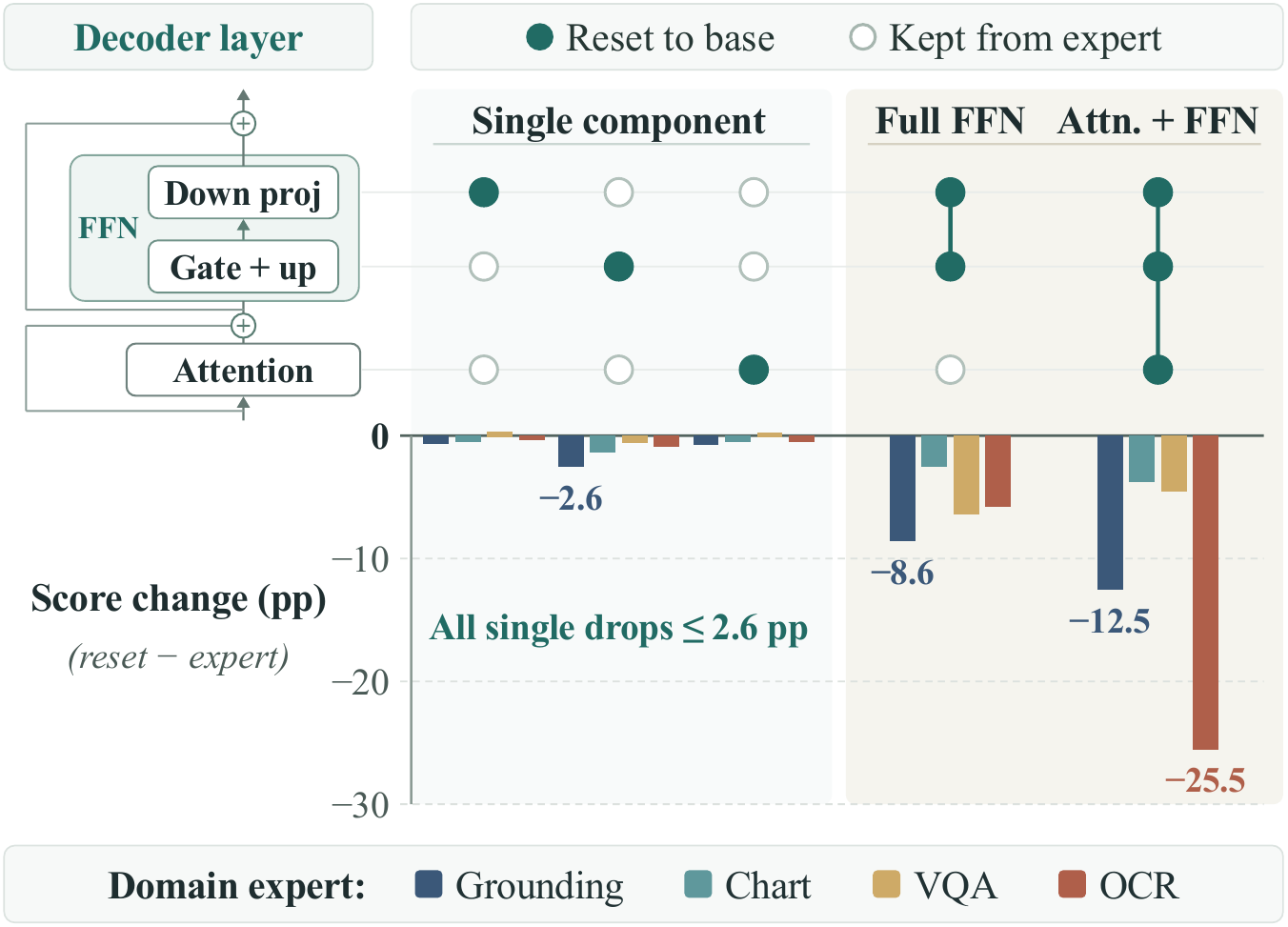}
  \caption{Resetting parts of each decoder layer of four Qwen3.5-9B experts to the
    base weights. Resetting one projection group at a time costs at most 2.6 points,
    whereas resetting the full FFN, or attention together with the FFN, costs up to
    8.6 and 25.5 points.}
  \label{fig:rollback}
\end{figure}

We find that the composition of modules within a layer matters more than any
single projection. In \Cref{fig:rollback}, resetting the attention, the gate
and up projections, or the down projection of every layer back to the base
weights changes each expert's score by at most 2.6 points, yet resetting
these projections together causes far larger drops. Matching each linear map
in isolation therefore cannot guarantee that the maps still compose
correctly: small errors in the query and key projections change the softmax
weights, and errors in the gate and up projections are multiplied before the
down projection. Fitting a whole block from the start, on the other hand, is
poorly conditioned when only a few hundred calibration prompts are available.

\projectname{} fits each layer at three granularities in turn, so that every
coarser stage starts from a well-conditioned solution of the finer one.
This report covers:
\begin{itemize}
  \item \textbf{Method.} A cascaded linear $\rightarrow$ component
        $\rightarrow$ block fitting procedure calibrated on unlabeled prompts
        with self-generated expert responses, using two-class modality
        balancing and per-expert expected-energy normalization (\Cref{sec:method}).
  \item \textbf{MergeBench-VL.} An open multimodal merging benchmark releasing
        twelve domain experts, three-tier calibration suites, and 25-benchmark
        cross-domain evaluations across Qwen3.5-9B and Gemma-4-12B-IT (\Cref{sec:experts}).
  \item \textbf{Results.} Comparisons with 14 merging baselines on 25 benchmarks,
        compute-matched stage ablations, and updates over the initial release
        (\Cref{sec:experiments,sec:improvements}).
\end{itemize}

\section{ModuleFit}
\label{sec:method}

\subsection{Problem Setup}
\label{sec:method-setup}

We merge $K$ specialist models with parameters $\Theta^{(1)},\dots,\Theta^{(K)}$,
all fine-tuned from a shared base model. For each expert $k$, we assume access
only to a small set of unlabeled domain prompts, without ground-truth answers
or the original training corpus. Calibrating on prompts alone supervises only
prompt-encoding states and leaves answer generation and end-of-turn transitions
unconstrained, which induces repetitive generation on long chain-of-thought
domains. Each expert $k$ therefore greedily generates its own response up to
the end-of-turn token on every prompt and appends the generated tokens to form
a self-generated calibration set $\mathcal{D}_k$ without external supervision.

A calibration sequence $x$ of $T$ tokens is represented in a decoder layer by
hidden states $\mathbf{H}\in\mathbb{R}^{T\times d}$, one row per token. The
language backbone stacks $L$ pre-norm decoder layers; layer $\ell$ maps
$\mathbf{H}^{(\ell-1)}$ to $\mathbf{H}^{(\ell)}$ sequentially through an
attention component and a feed-forward network (FFN):
\begin{equation}
  \mathbf{M}^{(\ell)} = \mathbf{H}^{(\ell-1)}
    + \mathrm{Attn}\big(\mathrm{Norm}_1(\mathbf{H}^{(\ell-1)})\big),
  \qquad
  \mathbf{H}^{(\ell)} = \mathbf{M}^{(\ell)}
    + \mathrm{FFN}\big(\mathrm{Norm}_2(\mathbf{M}^{(\ell)})\big),
  \label{eq:layer}
\end{equation}
where $\mathrm{Norm}_1$ and $\mathrm{Norm}_2$ are RMSNorm layers. Standard
attention uses query, key, value, and output projections
$\Theta_{\mathrm{attn}}=\{\mathbf{W}_{\mathrm{q}},\mathbf{W}_{\mathrm{k}},\mathbf{W}_{\mathrm{v}},\mathbf{W}_{\mathrm{o}}\}$
(with analogous gated projections in linear-attention layers), and the gated
FFN computes
$\mathrm{FFN}(\mathbf{u})=\mathbf{W}_{\mathrm{d}}\big(\phi(\mathbf{W}_{\mathrm{g}}\mathbf{u})\odot\mathbf{W}_{\mathrm{u}}\mathbf{u}\big)$
for each token vector $\mathbf{u}$ via gate, up, and down projections
$\Theta_{\mathrm{ffn}}=\{\mathbf{W}_{\mathrm{g}},\mathbf{W}_{\mathrm{u}},\mathbf{W}_{\mathrm{d}}\}$
and elementwise activation $\phi$. Together,
$\Theta_{\mathrm{attn}}\cup\Theta_{\mathrm{ffn}}$ are the two-dimensional
projection matrices that \projectname{} fits in each layer.

\paragraph{Dual-stream trajectories.}
When layers are merged sequentially from $\ell=1$ to $L$, residual errors in
early layers shift downstream activations away from each expert's native
distribution. For every sequence $x\in\mathcal{D}_k$, we track both the
\emph{expert stream} $\mathbf{H}_k^{(\ell)}(x)$ (after layer $\ell$ of unmerged
expert $k$) and the \emph{merged stream} $\hat{\mathbf{H}}_k^{(\ell)}(x)$
(after the already-fitted layers $1,\dots,\ell$). Targets are always evaluated
on the expert stream, whereas the module being fitted receives its inputs from
the merged stream, matching inference-time inputs and allowing deeper layers to
compensate for upstream drift.

\subsection{Modality-Balanced Expected-Energy Objective}
\label{sec:method-objective}

Let $\mathcal{M}\in\{\mathrm{attn},\mathrm{ffn},\mathrm{block}\}$ denote the
module fitted at an iterative stage, $f_{\mathcal{M}}$ its forward mapping, and
$\Theta_{\mathcal{M}}$ its projection matrices. For $x\in\mathcal{D}_k$, let
$\hat{\mathbf{U}}_k(x)$ be the merged-stream input entering $\mathcal{M}$ and
$\mathbf{Y}_k(x)$ the native output of expert $k$'s module on the expert
stream. Iterative stages minimize
\begin{equation}
  \mathcal{L}_{\mathcal{M}}(\Theta_{\mathcal{M}})
  = \frac{1}{K}\sum_{k=1}^{K}\frac{1}{|\mathcal{D}_k|}\sum_{x\in\mathcal{D}_k}
    \mathcal{D}_k^{\mathcal{M}}\big(f_{\mathcal{M}}(\hat{\mathbf{U}}_k(x);\Theta_{\mathcal{M}}),\,
    \mathbf{Y}_k(x)\big),
  \label{eq:objective}
\end{equation}
weighting every expert and every calibration sequence equally. Raw squared
error over multimodal sequences suffers from two severe imbalances:
\begin{itemize}
  \item \textbf{Two-class modality balancing.} High-resolution images produce
        hundreds or thousands of visual patch tokens alongside far fewer text
        tokens, while isolating scarce special delimiter tokens as a separate
        third class over-weights delimiters. We therefore partition token
        indices $\{1,\dots,T\}$ into two modality classes
        $\mathcal{C}=\{\mathrm{vis},\mathrm{txt}\}$: visual patch tokens
        $\mathcal{I}_{\mathrm{vis}}$ and all text plus special delimiter tokens
        $\mathcal{I}_{\mathrm{txt}}$. Letting
        $\mathcal{C}^{+}=\{c\in\mathcal{C}:|\mathcal{I}_c|>0\}$ denote the
        classes present in $x$ and $c(t)\in\mathcal{C}^{+}$ the class of token
        $t$, we assign token weights
        \begin{equation}
          w_t(x) = \frac{1}{|\mathcal{C}^{+}|\cdot|\mathcal{I}_{c(t)}|},
          \qquad
          \sum_{t=1}^{T} w_t(x) = 1,
          \label{eq:token-weights}
        \end{equation}
        so visual and text tokens each contribute half of the weight on
        multimodal sequences.
  \item \textbf{Per-expert expected-energy normalization.} Target activation
        magnitudes vary widely across experts, depths, and module stages, yet
        dividing each token individually by $\|\mathbf{y}_t\|_2^2$ assigns
        explosive gradients to near-zero-norm delimiter tokens. Instead, we
        normalize expert $k$'s weighted squared error by its expected target
        energy $\bar{E}_k^{\mathcal{M}}$ over $\mathcal{D}_k$:
        \begin{align}
          \mathcal{D}_k^{\mathcal{M}}(\hat{\mathbf{Y}},\mathbf{Y})
          &= \frac{1}{\bar{E}_k^{\mathcal{M}}}\sum_{t=1}^{T} w_t(x)\,\|\hat{\mathbf{y}}_t-\mathbf{y}_t\|_2^2,
          \label{eq:discrepancy} \\
          \bar{E}_k^{\mathcal{M}}
          &= \frac{1}{|\mathcal{D}_k|}\sum_{x'\in\mathcal{D}_k}\sum_{t'=1}^{T'}
            w_{t'}(x')\,\|\mathbf{y}_{k,t'}(x')\|_2^2.
          \label{eq:expected-energy}
        \end{align}
        Dividing by the scalar expectation $\bar{E}_k^{\mathcal{M}}$ equalizes
        gradient scales across specialists and stages while preserving relative
        token magnitudes within each expert.
\end{itemize}

\subsection{Cascaded Layer-Wise Optimization}
\label{sec:method-stages}

Layers are fitted sequentially for $\ell=1,\dots,L$ through three stages:
\begin{enumerate}
  \item \textbf{Linear.} Each projection $\mathbf{W}$ is fitted in closed form
        following intra-layer topological order
        ($\mathbf{W}_{\mathrm{q}},\mathbf{W}_{\mathrm{k}},\mathbf{W}_{\mathrm{v}}$
        before $\mathbf{W}_{\mathrm{o}}$, then
        $\mathbf{W}_{\mathrm{g}},\mathbf{W}_{\mathrm{u}}$ before
        $\mathbf{W}_{\mathrm{d}}$), so downstream projections observe refreshed
        features. Let $\hat{\mathbf{X}}_k(x)\in\mathbb{R}^{T\times d_{\mathrm{in}}}$
        (rows $\hat{\mathbf{x}}_{k,t}$) be the merged-stream input to
        $\mathbf{W}$ and $\mathbf{W}_k$ expert $k$'s weight matrix. Using the
        two-class weights $w_t(x)$ of \cref{eq:token-weights}, we minimize
        \begin{equation}
          \min_{\mathbf{W}}\;\frac{1}{K}\sum_{k=1}^{K}\frac{1}{|\mathcal{D}_k|}
            \sum_{x\in\mathcal{D}_k}\sum_{t=1}^{T}
            w_t(x)\,\big\|\hat{\mathbf{x}}_{k,t}\mathbf{W}^{\top}
            - \hat{\mathbf{x}}_{k,t}\mathbf{W}_k^{\top}\big\|_2^2.
          \label{eq:linear-obj}
        \end{equation}
        With $\boldsymbol{\Omega}(x)=\mathrm{Diag}(w_1(x),\dots,w_T(x))$, each
        expert's weighted input second moment is
        $\mathbf{G}_k = \frac{1}{|\mathcal{D}_k|}\sum_{x\in\mathcal{D}_k}
        \hat{\mathbf{X}}_k(x)^{\top}\boldsymbol{\Omega}(x)\hat{\mathbf{X}}_k(x)$,
        whose total token weight equals $1$ for every expert regardless of
        image resolution or response length (unlike unweighted RegMean and
        RegMean++~\citep{jin2022dataless,nguyen2025regmean++}). Applying
        off-diagonal shrinkage
        $\tilde{\mathbf{G}}_k=\alpha\mathbf{G}_k+(1-\alpha)\,\mathrm{Diag}(\mathbf{G}_k)$
        ($\alpha=0.3$) yields
        \begin{equation}
          \mathbf{W}^{\top} = \Big(\textstyle\sum_{k=1}^{K}\tilde{\mathbf{G}}_k\Big)^{-1}
            \textstyle\sum_{k=1}^{K}\tilde{\mathbf{G}}_k\mathbf{W}_k^{\top}.
          \label{eq:linear}
        \end{equation}
        For any dead input channel with
        $\big(\sum_{k=1}^{K}\tilde{\mathbf{G}}_k\big)_{ii}<10^{-6}$, inverting
        $\sum_{k=1}^{K}\tilde{\mathbf{G}}_k$ can amplify column $i$ by up to
        $1.85\times 10^{5}\times$; we mask inactive channels to retain the
        equal-weight expert average and solve \cref{eq:linear} on active channels.
  \item \textbf{Component.} Initialized from Stage~1, Stage~2 restores
        nonlinear intra-component composition under
        \cref{eq:objective,eq:discrepancy,eq:expected-energy}. We first feed
        $\mathrm{Norm}_1(\hat{\mathbf{H}}_k^{(\ell-1)})$ into the merged
        attention module and jointly optimize $\Theta_{\mathrm{attn}}$ against
        expert $k$'s native pre-residual output
        $\mathrm{Attn}_k\big(\mathrm{Norm}_{1,k}(\mathbf{H}_k^{(\ell-1)})\big)$.
        We then propagate $\hat{\mathbf{H}}_k^{(\ell-1)}$ through the fitted
        attention branch to refresh
        $\hat{\mathbf{M}}_k^{(\ell)}=\hat{\mathbf{H}}_k^{(\ell-1)}+\mathrm{Attn}\big(\mathrm{Norm}_1(\hat{\mathbf{H}}_k^{(\ell-1)})\big)$,
        and jointly optimize $\Theta_{\mathrm{ffn}}$ on
        $\mathrm{Norm}_2(\hat{\mathbf{M}}_k^{(\ell)})$ against
        $\mathrm{FFN}_k\big(\mathrm{Norm}_{2,k}(\mathbf{M}_k^{(\ell)})\big)$.
  \item \textbf{Block.} Starting from Stage~2, Stage~3 reconciles upstream
        skip-connection drift and cross-component coupling by jointly refining
        $\Theta_{\mathrm{attn}}\cup\Theta_{\mathrm{ffn}}$ under
        \cref{eq:objective,eq:discrepancy,eq:expected-energy} at half the
        Stage~2 learning rate against expert $k$'s post-residual block output
        $\mathbf{H}_k^{(\ell)}$ from merged input $\hat{\mathbf{H}}_k^{(\ell-1)}$,
        then forwards $\hat{\mathbf{H}}_k^{(\ell-1)}$ to produce
        $\hat{\mathbf{H}}_k^{(\ell)}$ for layer $\ell+1$.
\end{enumerate}

\paragraph{Implementation.}
Stages~2 and~3 each run 100 full-batch Adam steps (learning rates
$2\times 10^{-6}$ and $1\times 10^{-6}$ on Qwen3.5-9B; $5\times 10^{-6}$ and
$2.5\times 10^{-6}$ on Gemma-4-12B-IT). All parameters initialize from the
equal-weight expert average; token embeddings, frozen visual modules, and
one-dimensional RMSNorm scales remain fixed at this average, while the
language-modeling head is fitted in closed form via \cref{eq:linear} on final
normalized hidden states. Replacing $(\mathbf{H}^{(\ell-1)},\hat{\mathbf{H}}^{(\ell-1)})$
with $(\mathbf{H}^{(\ell)},\hat{\mathbf{H}}^{(\ell)})$ after each layer keeps
GPU memory independent of model depth $L$.

\section{MergeBench-VL: Multimodal Merging Benchmark}
\label{sec:experts}

Existing model-merging suites largely evaluate text classification or narrow
single-format tasks, whereas multimodal merging must reconcile specialists with
heterogeneous behaviors---bounding-box grounding, desktop GUI clicking,
multi-step chart reasoning, dense document OCR, open-ended visual question
answering, and 3D spatial reasoning---across distinct architectures. We release
\textbf{MergeBench-VL}, an open benchmark comprising:
(i)~twelve standalone specialist checkpoints fine-tuned across six domains from
Qwen3.5-9B (32 hybrid linear/full-attention decoder layers) and Gemma-4-12B-IT
(48 standard decoder layers);
(ii)~36 model-specific calibration JSONL files backed by a unified archive of
34{,}269 images; and
(iii)~complete 25-benchmark cross-domain evaluation matrices for both base
models and all twelve experts.

\subsection{Specialist Domains}
\label{sec:expert-domains}

\Cref{tab:expert-data} details the training mixtures and evaluation splits shared
by both model families across the six specialist domains (2.02M training
examples in total):
\textbf{Grounding} targets referring-expression box localization;
\textbf{Chart} combines chart QA with chain-of-thought quantitative reasoning;
\textbf{VQA} covers compositional, knowledge-intensive, and assistive visual QA;
\textbf{OCR} spans scene text, multi-page documents, infographics, key-value
forms, and table verification;
\textbf{GUI} targets single-step element localization on high-resolution
desktop interfaces; and
\textbf{Embodied} trains multi-view and 3D spatial mental modeling.
To measure retention of capabilities not targeted by any specialist,
MergeBench-VL also evaluates seven equally weighted \textbf{Common} benchmarks:
MMStar (1{,}500), CVBench-3D (1{,}200), BabyVision (388), MathVision (3{,}040),
SafetyVision (433), HRBench-8K (800), and VStar (191).

\begin{table}[!ht]
  \centering
  \caption{Training mixtures and evaluation splits across the six MergeBench-VL specialist domains.}
  \label{tab:expert-data}
  \small
  \setlength{\tabcolsep}{4pt}
  \begin{tabularx}{\linewidth}{@{}l r X L{0.31\linewidth}@{}}
    \toprule
    Domain & Total & Training sources (examples) & Evaluation splits (examples) \\
    \midrule
    Grounding & 394K & RefCOCO (37.5K), RefCOCO+ (37.5K), RefCOCOg (25K), GRefCOCO (99.1K), Visual Genome (100K), Flickr30k (95.3K)
      & RefCOCO test (5{,}657), RefCOCO+ test (5{,}726), RefCOCOg test (9{,}602), GRefCOCO testA (19{,}200) \\
    \addlinespace[2pt]
    Chart & 131K & ChartQA-CoT v3 (41.2K), DVQA (80K), OpenCQA (5.4K), ChartX QA val (4.8K)
      & ChartX test (1{,}152), ChartQA test (2{,}500) \\
    \addlinespace[2pt]
    VQA & 367K & GQA (80K), VQA~v2 (80K), OK-VQA (9.0K), VizWiz (20.5K), CogVLM (76.6K), LLaVA-Instruct (100.5K)
      & GQA val (132{,}062), OK-VQA test (5{,}046), VizWiz test (8{,}000) \\
    \addlinespace[2pt]
    OCR & 717K & DocVQA (39.5K), InfoVQA (23.9K), OCRVQA (100K), TextVQA (34.6K), TextCaps (109.8K), ST-VQA (26.1K), SynthDog-en (100K), LLaVAR (177.5K), DeepForm (3.1K), Kleister Charity (10.4K), TabFact (91.8K)
      & OCRVQA val (100{,}032), TextVQA val (5{,}000), SynthDog-en (500), DeepForm (435), KLC (2{,}713) \\
    \addlinespace[2pt]
    GUI & 17K & GUI-SD (7.0K), DeskForge single-click episodes (10K)
      & ScreenSpot-Pro (1{,}581), UI-Vision (5{,}479) \\
    \addlinespace[2pt]
    Embodied & 396K & VSI-590K single-image (216.5K), MindCube multiview QA (10K), LLaVA-3D 20-frame QA (169.8K)
      & ViewSpatial-Bench (5{,}712), MindCube-Tiny (1{,}050) \\
    \bottomrule
  \end{tabularx}
\end{table}

\subsection{Expert Fine-Tuning Recipe}
\label{sec:expert-recipe}

All twelve specialists perform full-parameter fine-tuning of the language model
while keeping the vision encoder and vision--language projector frozen, ensuring
a shared visual pathway across experts of the same family. Supervised
fine-tuning (SFT) uses AdamW in bfloat16 with global batch size 64 and a cosine
schedule with 5\% warmup (constant learning rate on the 266-step Gemma GUI
expert); \Cref{tab:expert-hparams} lists per-domain hyperparameters.

\begin{table}[!ht]
  \centering
  \caption{SFT settings of the MergeBench-VL specialists ($^{\ast}$Gemma Chart adds response filtering and GRPO).}
  \label{tab:expert-hparams}
  \small
  \begin{tabular*}{\linewidth}{@{\extracolsep{\fill}}l ccc ccc@{}}
    \toprule
    & \multicolumn{3}{c}{Qwen3.5-9B} & \multicolumn{3}{c}{Gemma-4-12B-IT} \\
    \cmidrule(lr){2-4}\cmidrule(l){5-7}
    Domain & Learning rate & Epochs & Max tokens & Learning rate & Epochs & Max tokens \\
    \midrule
    Grounding & $1\times 10^{-6}$   & 1 & 10{,}000 & $1\times 10^{-6}$   & 1 & 10{,}000 \\
    Chart     & $1\times 10^{-5}$   & 2 & 10{,}000 & $1\times 10^{-6}$   & 1 & 10{,}000$^{\ast}$ \\
    VQA       & $1\times 10^{-5}$   & 2 & 10{,}000 & $1\times 10^{-6}$   & 1 & 10{,}000 \\
    OCR       & $1\times 10^{-5}$   & 2 & 16{,}384 & $1\times 10^{-6}$   & 1 & 10{,}000 \\
    GUI       & $2.5\times 10^{-6}$ & 1 & 10{,}000 & $2.5\times 10^{-6}$ & 1 & 10{,}000 \\
    Embodied  & $5\times 10^{-6}$   & 1 & 10{,}000 & $1\times 10^{-6}$   & 1 & 10{,}000 \\
    \bottomrule
  \end{tabular*}
\end{table}

Two architecture-specific pathologies emerged on Gemma-4-12B-IT and are
resolved in the released checkpoints:
(1)~\emph{Embodied weight-drift control.} Training Gemma Embodied at
$5\times 10^{-6}$ caused parameter norms to drift roughly $5\times$ farther
from the base model than other domains, collapsing its Common~(7) average to
$32.74\%$; lowering the SFT learning rate to $1\times 10^{-6}$ restored
Common~(7) to $57.85\%$ while improving in-domain accuracy.
(2)~\emph{Chart response filtering with KL-anchored GRPO.} Long Qwen-style
chain-of-thought traces in ChartQA-CoT caused repetitive, non-terminating
generations on Gemma-4-12B-IT. Filtering SFT target responses below 2{,}000
tokens and applying KL-anchored GRPO post-training
($\mathrm{lr}: 10^{-7}\to 3\times 10^{-8}$, up to 8{,}192 completion tokens,
updating only the language model) eliminated generation loops and lifted Gemma
Chart accuracy from $71.40\%$ to $72.37\%$.

\subsection{Specialist Gains with Calibration Pools}
\label{sec:expert-pools}

\Cref{tab:expert-gain} reports own-domain gains for all twelve experts, lifting
the 18-benchmark specialist average by $+12.26$ points on Qwen3.5-9B
($69.22\%\to 81.48\%$) and $+13.71$ points on Gemma-4-12B-IT
($55.10\%\to 68.81\%$). Meanwhile, the cross-domain matrices in
\Cref{app:qwen-benchmarks,app:gemma-benchmarks} expose sharp specialization
trade-offs: Qwen's Chart expert drops below $1\%$ on GUI grounding, and Qwen's
OCR and Embodied experts lose over $34$ points on MathVision, showing why any
single specialist fails outside its domain.

\newcommand{\gainbar}[1]{%
  \begin{tikzpicture}[x=0.5mm,y=1mm,baseline=-0.6ex]
    \path[use as bounding box] (0,-1) rectangle (30,1);
    \fill[TableBand] (0,-0.65) rectangle (30,0.65);
    \fill[LinkBlue] (0,-0.65) rectangle (#1,0.65);
  \end{tikzpicture}\hspace{1.5mm}\makebox[11mm][l]{\textcolor{LinkBlue}{\bfseries +#1}}}

\begin{table}[!ht]
  \centering
  \caption{Own-domain average scores (\%) of each base model and its experts; bars show each expert's gain.}
  \label{tab:expert-gain}
  \small
  \setlength{\tabcolsep}{3pt}
  \begin{tabular*}{\linewidth}{@{\extracolsep{\fill}}l rrl rrl@{}}
    \toprule
    & \multicolumn{3}{c}{Qwen3.5-9B} & \multicolumn{3}{c}{Gemma-4-12B-IT} \\
    \cmidrule(lr){2-4}\cmidrule(l){5-7}
    Domain (benchmarks) & Base & Expert & Gain & Base & Expert & Gain \\
    \midrule
    Grounding (4) & 78.59 & 91.08 & \gainbar{12.49} & 71.49 & 90.33 & \gainbar{18.84} \\
    Chart (2)     & 74.68 & 78.84 & \gainbar{4.16}  & 71.15 & 72.37 & \gainbar{1.22} \\
    VQA (3)       & 72.86 & 79.82 & \gainbar{6.96}  & 68.33 & 71.82 & \gainbar{3.49} \\
    OCR (5)       & 75.14 & 91.60 & \gainbar{16.46} & 52.47 & 76.12 & \gainbar{23.65} \\
    GUI (2)       & 51.69 & 55.85 & \gainbar{4.16}  &  4.96 & 10.65 & \gainbar{5.69} \\
    Embodied (2)  & 42.28 & 67.74 & \gainbar{25.46} & 43.10 & 57.58 & \gainbar{14.48} \\
    \midrule
    Expert (18)   & 69.22 & 81.48 & \gainbar{12.26} & 55.10 & 68.81 & \gainbar{13.71} \\
    \bottomrule
  \end{tabular*}
\end{table}

To standardize calibration-based merging without test leakage, MergeBench-VL
deduplicates training candidates within each domain against the 18 evaluated
test splits by image filename and normalized COCO identifier, formats prompts
in each model family's native chat template and bounding-box coordinate
convention, and releases three calibration tiers per backbone and domain across
a shared archive of 34{,}269 unique images:
\begin{itemize}
  \item \texttt{3k}: 3{,}000 randomly sampled training prompts per domain for
        broad input-distribution estimation;
  \item \texttt{1k}: 1{,}024 discriminative prompts per domain on which the
        base model fails and the domain expert succeeds;
  \item \texttt{expert\_responses\_256}: greedy self-generated continuations up
        to the end-of-turn token from each domain expert on 256 seed-42 prompts
        drawn from \texttt{1k}, providing label-free calibration across both
        prompt encoding and answer generation.
\end{itemize}

\section{Experiments}
\label{sec:experiments}

\subsection{Experimental Setup}
\label{sec:exp-setup}

For each backbone we merge all six MergeBench-VL domain experts into a single
checkpoint. Calibration-dependent baselines and \projectname{} draw unlabeled
calibration sequences from each family's \texttt{expert\_responses\_256} pool
(256 prompt-plus-continuation sequences per expert for \projectname{}, RegMean,
RegMean++, and ProDistill; 32 for ESM), while Expert-Merging++ rolls out its
own continuations on 10 unlabeled prompts per expert sampled from \texttt{1k}.
\projectname{} runs 100 full-batch Adam steps per iterative stage. We evaluate
on all 18 specialist benchmarks of \Cref{tab:expert-data} and all seven Common
benchmarks, weighting every benchmark within an average equally, and compare
against 14 baselines spanning rule-based merging
(Mean~\citep{wortsman2022model}, Task Arithmetic~\citep{ilharco2022editing},
SVC~\citep{li2026shared}, CSP~\citep{sunrevisiting}, ESM~\citep{li2026model})
and optimization-based merging (PoE-EBM~\citep{bui2026model},
Expert-Merging++~\citep{zhang2026expert}, ProDistill~\citep{xu2025scalable},
RegMean~\citep{jin2022dataless}, RegMean++~\citep{nguyen2025regmean++},
WUDI~\citep{cheng2025whoever}, OptMerge~\citep{wei2026optmerge}).

\subsection{Six-Expert Merging Results}
\label{sec:exp-main}

\Cref{tab:merging} summarizes overall specialist and general averages on both
backbones (\Cref{app:qwen-benchmarks,app:gemma-benchmarks} report all 25
per-benchmark tables).
\keyinsight{On Qwen3.5-9B, \projectname{} reaches 99.4\% of the routed-expert
specialist average while achieving the highest general average among all merges.}
It is the only method above 80\% on Expert~(18), outperforming the strongest
baseline (Mean + SVC, 77.97\%) by 2.99 points while retaining 97.2\% of the
base model's Common~(7) score. On Gemma-4-12B-IT, \projectname{} likewise leads
all merges on Expert~(18) at 66.64\% (96.8\% of the routed experts, closing
84.2\% of the base-to-expert gap and exceeding the best baseline ESM by 0.89
points) while retaining 96.3\% of base general capability (60.95\% vs.\ 62.65\%
for Mean + CSP, which improves Expert~(18) by only 3.12 points over the base
model).

\begin{table}[!ht]
  \centering
  \caption{Six-expert merging on MergeBench-VL (\%). ``Expert'' averages the 18
    specialist benchmarks and ``Common'' the seven general benchmarks. The
    routed-expert row evaluates each benchmark with its own domain expert; the
    best merge in each column is highlighted.}
  \label{tab:merging}
  \small
  \begin{tabular*}{\linewidth}{@{\extracolsep{\fill}}lrrrr@{}}
    \toprule
    & \multicolumn{2}{c}{Qwen3.5-9B} & \multicolumn{2}{c}{Gemma-4-12B-IT} \\
    \cmidrule(lr){2-3}\cmidrule(l){4-5}
    Model or method & Expert (18) & Common (7) & Expert (18) & Common (7) \\
    \midrule
    Base model              & 69.22 & 71.69 & 55.10 & 63.28 \\
    Routed experts          & 81.48 & ---   & 68.81 & ---   \\
    \midrule
    Mean                    & 74.07 & 65.83 & 58.09 & 62.50 \\
    Mean + SVC              & 77.97 & 65.60 & 62.51 & 54.51 \\
    Mean + CSP              & 73.99 & 66.08 & 58.22 & \tablegain{62.65} \\
    Task Arithmetic (TA)    & 54.73 & 59.71 & 22.97 & 38.89 \\
    TA + SVC                & 77.77 & 65.25 & 62.83 & 54.71 \\
    TA + CSP                & 56.53 & 60.14 & 25.83 & 40.85 \\
    ESM                     & 52.02 & 58.67 & 65.75 & 55.70 \\
    PoE-EBM                 & 73.30 & 67.13 & 57.36 & 52.92 \\
    Expert-Merging++        & 73.71 & 62.91 & 58.58 & 53.38 \\
    ProDistill              & 77.95 & 66.84 & 60.66 & 58.16 \\
    RegMean                 & 76.25 & 66.58 & 62.74 & 62.14 \\
    RegMean++               & 77.71 & 67.59 & 12.23 & 20.15 \\
    WUDI                    & 77.49 & 69.26 & 64.44 & 57.98 \\
    OptMerge                & 73.88 & 66.22 & 58.14 & 62.52 \\
    \midrule
    \projectname            & \tablegain{80.96} & \tablegain{69.65}
                            & \tablegain{66.64} & 60.95 \\
    \bottomrule
  \end{tabular*}
\end{table}

\Cref{tab:retention} breaks down \projectname{}'s domain-level retention
(merged score divided by the corresponding specialist's score). On Qwen3.5-9B,
every domain retains more than 97.2\% of specialist accuracy and four domains
(Grounding, VQA, OCR, and Embodied) exceed 99.3\%. On Gemma-4-12B-IT,
\projectname{} surpasses the individual GUI specialist (109.4\%), retains nearly
99\% on Grounding and Chart, and preserves 93.4--96.2\% across VQA, Embodied,
and OCR.

\begin{table}[!ht]
  \centering
  \caption{Per-domain retention of \projectname{} (merged / expert score, \%); the dashed line marks 100\%.}
  \label{tab:retention}
  \small
  \setlength{\tabcolsep}{1.5pt}
  \begin{tabular*}{\linewidth}{@{\extracolsep{\fill}}l rr l rr l@{}}
    \toprule
    & \multicolumn{3}{c}{Qwen3.5-9B} & \multicolumn{3}{c}{Gemma-4-12B-IT} \\
    \cmidrule(lr){2-4}\cmidrule(l){5-7}
    Domain & Expert & Merged & Retention & Expert & Merged & Retention \\
    \midrule
    Grounding & 91.08 & 90.95 & \expertretention{99.86}  & 90.33 & 89.27 & \expertretention{98.83} \\
    Chart     & 78.84 & 76.70 & \expertretention{97.29}  & 72.37 & 71.62 & \expertretention{98.96} \\
    VQA       & 79.82 & 79.80 & \expertretention{99.97}  & 71.82 & 67.10 & \expertretention{93.43} \\
    OCR       & 91.60 & 91.44 & \expertretention{99.83}  & 76.12 & 73.26 & \expertretention{96.24} \\
    GUI       & 55.85 & 54.43 & \expertretention{97.46}  & 10.65 & 11.65 & \expertretention{109.39} \\
    Embodied  & 67.74 & 67.30 & \expertretention{99.35}  & 57.58 & 54.17 & \expertretention{94.08} \\
    \midrule
    & & & \expertretentionaxis & & & \expertretentionaxis \\
    \bottomrule
  \end{tabular*}
\end{table}

\subsection{Stage Granularity Ablations}
\label{sec:exp-ablation}

To verify that gains come from multi-granularity cascading rather than extra
gradient steps, \Cref{tab:ablation} evaluates all six non-empty stage subsets
on Qwen3.5-9B under the same 256 self-generated calibration sequences,
two-class expected-energy objective, and total iterative budget: omitting the
linear stage reallocates 150 steps each to component and block fitting,
omitting either iterative stage allocates 200 steps to the remaining one,
single-granularity iterative variants run 300 steps per stage, and Only linear
uses closed-form alignment alone.

\begin{table}[!ht]
  \centering
  \caption{Compute-matched stage ablations on Qwen3.5-9B. Steps in parentheses
    are per iterative stage (\texttt{L} denotes closed-form linear alignment).
    The top row reports full \projectname{} scores (\%); ablation rows report
    percentage-point changes relative to full \projectname{}.}
  \label{tab:ablation}
  \small
  \begin{tabular*}{\linewidth}{@{\extracolsep{\fill}}llrrr@{}}
    \toprule
    Variant & Stages & Expert (18) & Common (7) & All (25) \\
    \midrule
    \projectname{} (full) & L + Attn/FFN (100) + Block (100) & \tablegain{80.96} & \tablegain{69.65} & \tablegain{77.79} \\
    \midrule
    w/o linear            & Attn/FFN (150) + Block (150)     & $-0.08$ & $-0.27$ & $-0.13$ \\
    w/o Attn/FFN          & L + Block (200)                  & $+0.04$ & $-0.26$ & $-0.04$ \\
    w/o block             & L + Attn/FFN (200)               & $-0.15$ & $-0.36$ & $-0.20$ \\
    \midrule
    Only linear           & L                                & $-1.59$ & $-2.06$ & $-1.72$ \\
    Only Attn/FFN         & Attn/FFN (300)                   & $-0.20$ & $-0.64$ & $-0.32$ \\
    Only block            & Block (300)                      & $-0.26$ & $-0.29$ & $-0.27$ \\
    \bottomrule
  \end{tabular*}
\end{table}

Across the 25-benchmark overall average, every transition from one granularity
($-1.72$ to $-0.27$ points) to two granularities ($-0.20$ to $-0.04$ points)
and finally to all three granularities ($77.79\%$) strictly improves accuracy,
and full \projectname{} achieves the strongest Common~(7) retention ($+0.26$ to
$+2.06$ points above every ablation). In particular, Only linear leaves high
nonlinear composition error (32-layer mean calibration discrepancy
$\mathcal{L}_{\mathrm{block}}=0.1315$ vs.\ $0.0448$ for full \projectname{}),
costing $1.59$ points on Expert~(18) and $2.06$ points on Common~(7). Removing
any single stage likewise degrades the specialist--generalist balance: omitting
closed-form linear initialization costs $0.27$ Common points despite $50\%$
more gradient steps, omitting component fitting raises $\mathcal{L}_{\mathrm{block}}$
to $0.0485$ and drops $0.26$ Common points when attention and FFN errors cancel
only at the block sum, and omitting block refinement leaves cross-component
residual drift unresolved ($\mathcal{L}_{\mathrm{block}}=0.0475$), costing
$0.15$ points on Expert~(18), $0.36$ points on Common~(7), and $0.20$ points
across all 25 benchmarks.

\section{Improvements over the Initial Release}
\label{sec:improvements}

Compared with the initial preprint and \textbf{MergeBench-VL} v1 release, this
version resolves the previously noted methodological and specialist issues:
\begin{itemize}
  \item \textbf{Two-class expected-energy objective.} The initial release split
        tokens into three classes (\texttt{image}, \texttt{text},
        \texttt{special}) and divided each token loss by $\|\mathbf{y}_t\|_2^2$,
        over-weighting low-norm delimiters. Folding delimiters into
        $\mathcal{C}=\{\mathrm{vis},\mathrm{txt}\}$ and normalizing by each
        expert's expected target energy $\bar{E}_k^{\mathcal{M}}$
        (\Cref{eq:discrepancy,eq:expected-energy}) stabilizes optimization across
        layers and experts.
  \item \textbf{Self-generated response calibration.} Appending each expert's
        greedy continuation to the 256 unlabeled prompts
        (\texttt{expert\_responses\_256}) supervises answer generation and
        stopping transitions without ground-truth labels, resolving greedy chart
        repetition on Qwen3.5-9B (Chart retention $95.1\%\to 97.3\%$) and lifting
        \projectname{} from $80.61\%\to 80.96\%$ on Expert~(18) and
        $69.44\%\to 69.65\%$ on Common~(7); all calibration-based baselines and
        stage ablations (\Cref{tab:ablation}) are re-evaluated under this protocol.
  \item \textbf{Upgraded Gemma Chart specialist.} Filtering SFT responses below
        2{,}000 tokens and applying KL-anchored GRPO eliminates non-terminating
        reasoning loops in the Gemma-4-12B-IT Chart expert, raising its score
        from $71.40\%$ to $72.37\%$ ($68.70\%\to 68.81\%$ on Expert~18); four
        upstream-misaligned ChartX calibration pairs were also repaired.
  \item \textbf{Complete dual-backbone evaluations.} Completing all 14 baselines
        on Gemma-4-12B-IT alongside tuned iterative learning rates
        ($5\times 10^{-6}$ and $2.5\times 10^{-6}$) lifts Gemma \projectname{}
        from $65.96\%\to 66.64\%$ on Expert~(18) and $60.00\%\to 60.95\%$ on
        Common~(7), with full 25-benchmark tables in
        \Cref{app:qwen-benchmarks,app:gemma-benchmarks}.
\end{itemize}

\hypertarget{report-references}{}
\bibliographystyle{unsrtnat}
\compactreferences
\bibliography{references}

\clearpage
\appendix
\begingroup
\setlength{\intextsep}{5pt plus 1pt minus 1pt}
\renewcommand{\arraystretch}{0.88}
\newcommand{\benchhdr}[2]{\begin{tabular}[b]{@{\extracolsep{0pt}}r@{}}#1\\[-1pt]#2\end{tabular}}

\section{Qwen3.5-9B MergeBench-VL Results by Benchmark}
\label{app:qwen-benchmarks}

In \Cref{tab:six-grounding-chart-vqa,tab:six-ocr-gui-embodied,tab:six-common}, the best merge per column is bold and the runner-up is underlined.
\vspace{-4pt}

\begin{table}[H]
  \centering
  \caption{Grounding, chart, and VQA benchmarks on MergeBench-VL for Qwen3.5-9B (\%).}
  \label{tab:six-grounding-chart-vqa}
  \footnotesize
  \setlength{\tabcolsep}{1.5pt}
  \begin{tabular*}{\linewidth}{@{\extracolsep{\fill}}lrrrrrrrrr@{}}
    \toprule
     & \multicolumn{4}{c}{Grounding} & \multicolumn{2}{c}{Chart} & \multicolumn{3}{c}{VQA} \\
    \cmidrule(lr){2-5}\cmidrule(lr){6-7}\cmidrule(lr){8-10}
    Model or method & \benchhdr{RefCOCO}{test} & \benchhdr{RefCOCO+}{test} & \benchhdr{RefCOCOg}{test} & \benchhdr{GRefCOCO}{testA} & \benchhdr{ChartX}{test} & \benchhdr{ChartQA}{test} & \benchhdr{GQA}{val} & \benchhdr{OK-VQA}{test} & \benchhdr{VizWiz}{test} \\
    \midrule
    Qwen3.5-9B base & 91.02 & 85.78 & 87.83 & 49.72 & 64.32 & 85.04 & 78.79 & 69.88 & 69.90 \\
    Grounding expert & 94.31 & 92.05 & 90.37 & 87.58 & 65.89 & 86.20 & 78.89 & 67.02 & 65.70 \\
    Chart expert & 78.96 & 73.72 & 75.82 & 44.63 & 68.75 & 88.92 & 74.98 & 66.41 & 65.16 \\
    VQA expert & 56.05 & 50.75 & 52.96 & 45.03 & 63.28 & 83.48 & 83.12 & 71.19 & 85.15 \\
    OCR expert & 52.40 & 47.90 & 49.68 & 37.92 & 64.84 & 82.84 & 75.95 & 61.87 & 61.44 \\
    GUI expert & 89.57 & 83.64 & 88.37 & 43.41 & 64.50 & 85.96 & 79.62 & 69.94 & 67.36 \\
    Embodied expert & 87.66 & 81.59 & 84.96 & 48.31 & 57.81 & 79.92 & 74.33 & 56.42 & 48.19 \\
    \midrule
    Mean & 92.28 & 87.74 & 89.12 & 58.12 & 66.15 & \underline{82.48} & 81.98 & 70.21 & 64.34 \\
    Mean + SVC & 92.66 & 89.22 & 88.66 & 73.52 & 67.36 & 82.36 & 81.83 & \textbf{71.48} & 73.85 \\
    Mean + CSP & 92.29 & 87.67 & 89.25 & 57.95 & 66.41 & 82.16 & 82.01 & 70.06 & 64.49 \\
    TA & 19.00 & 15.60 & 19.16 & 32.78 & 62.67 & 78.32 & 74.97 & 65.32 & 69.38 \\
    TA + SVC & 92.28 & 89.07 & 87.89 & 73.95 & 66.06 & 82.20 & 81.69 & \underline{71.24} & 73.61 \\
    TA + CSP & 29.34 & 23.77 & 28.55 & 39.23 & 63.54 & 75.40 & 74.80 & 64.57 & 65.99 \\
    ESM & 7.85 & 6.51 & 11.52 & 32.16 & 55.30 & 73.40 & 74.00 & 62.78 & 76.45 \\
    PoE-EBM & \underline{94.27} & \underline{91.84} & \underline{90.27} & 81.27 & 66.32 & 81.76 & 80.82 & 69.30 & 65.28 \\
    Expert-Merging++ & 89.91 & 83.57 & 85.46 & 64.90 & 62.67 & 80.28 & 79.24 & 64.76 & 65.67 \\
    ProDistill & 93.39 & 91.76 & 88.61 & \underline{82.66} & 64.15 & 81.16 & \underline{83.16} & 70.65 & \underline{82.79} \\
    RegMean & 93.76 & 90.29 & 89.88 & 70.72 & \underline{68.06} & 82.32 & 82.26 & 71.05 & 69.41 \\
    RegMean++ & \textbf{94.40} & 91.67 & \textbf{90.34} & 75.98 & \underline{68.06} & 81.60 & 82.53 & 70.93 & 78.05 \\
    WUDI & 94.01 & 91.18 & 89.63 & 81.14 & 64.50 & \underline{82.48} & 79.79 & 70.15 & 63.65 \\
    OptMerge & 92.29 & 87.62 & 89.24 & 58.47 & 66.23 & 82.28 & 81.94 & 69.20 & 63.85 \\
    \midrule
    \projectname & 94.03 & \textbf{92.54} & 88.69 & \textbf{88.53} & \textbf{68.32} & \textbf{85.08} & \textbf{83.42} & 71.07 & \textbf{84.92} \\
    \bottomrule
  \end{tabular*}
\end{table}

\begin{table}[H]
  \centering
  \caption{OCR, GUI, and embodied benchmarks on MergeBench-VL for Qwen3.5-9B (\%).}
  \label{tab:six-ocr-gui-embodied}
  \footnotesize
  \setlength{\tabcolsep}{1.5pt}
  \begin{tabular*}{\linewidth}{@{\extracolsep{\fill}}lrrrrrrrrr@{}}
    \toprule
     & \multicolumn{5}{c}{OCR} & \multicolumn{2}{c}{GUI} & \multicolumn{2}{c}{Embodied} \\
    \cmidrule(lr){2-6}\cmidrule(lr){7-8}\cmidrule(lr){9-10}
    Model or method & OCRVQA & TextVQA & \benchhdr{SynthDog}{en} & DeepForm & KLC & \benchhdr{ScreenSpot}{Pro} & UI-Vision & \benchhdr{ViewSpatial}{Bench} & \benchhdr{MindCube}{Tiny} \\
    \midrule
    Qwen3.5-9B base & 80.52 & 82.52 & 52.60 & 70.80 & 89.27 & 62.18 & 41.20 & 43.50 & 41.05 \\
    Grounding expert & 78.86 & 82.88 & 71.40 & 64.83 & 86.18 & 63.76 & 43.76 & 44.75 & 37.52 \\
    Chart expert & 66.93 & 78.40 & 2.60 & 50.11 & 81.64 & 0.32 & 0.53 & 25.67 & 28.86 \\
    VQA expert & 77.26 & 77.70 & 56.00 & 62.99 & 65.20 & 55.34 & 29.09 & 44.59 & 40.38 \\
    OCR expert & 86.17 & 83.96 & 96.20 & 95.17 & 96.50 & 58.06 & 32.96 & 45.03 & 41.05 \\
    GUI expert & 81.81 & 83.08 & 76.40 & 73.33 & 88.50 & 65.59 & 46.10 & 43.68 & 36.86 \\
    Embodied expert & 63.79 & 73.78 & 79.00 & 70.11 & 80.76 & 9.23 & 4.10 & 51.86 & 83.62 \\
    \midrule
    Mean & 82.45 & \textbf{84.12} & 95.80 & 82.07 & 89.97 & 67.11 & 39.32 & 49.05 & 50.86 \\
    Mean + SVC & \underline{85.74} & 83.80 & 96.20 & 92.41 & \underline{95.95} & 66.10 & 36.34 & 50.56 & 75.33 \\
    Mean + CSP & 82.41 & 84.04 & 95.60 & 81.84 & 89.57 & 66.98 & 39.28 & 49.05 & 50.76 \\
    TA & 78.95 & 79.64 & 93.80 & 91.03 & 94.77 & 0.00 & 0.00 & 48.84 & 60.86 \\
    TA + SVC & 85.60 & 83.54 & 95.80 & \underline{92.87} & 95.72 & 64.07 & 35.68 & 51.16 & 77.43 \\
    TA + CSP & 81.21 & 78.32 & 93.40 & 91.95 & 94.95 & 0.00 & 0.00 & 49.84 & 62.76 \\
    ESM & 83.15 & 75.24 & 79.40 & 83.68 & 87.21 & 0.00 & 0.00 & 47.64 & \underline{80.10} \\
    PoE-EBM & 77.13 & 82.74 & 87.00 & 65.06 & 84.37 & 66.92 & \textbf{45.72} & 47.16 & 42.19 \\
    Expert-Merging++ & 75.47 & 80.08 & 95.80 & 90.34 & 94.21 & 63.88 & 32.56 & 49.32 & 68.57 \\
    ProDistill & 85.18 & 83.10 & \underline{96.60} & 90.11 & 95.10 & 65.28 & 38.55 & 50.04 & 60.76 \\
    RegMean & 82.64 & 84.00 & 95.80 & 88.28 & 93.51 & 66.92 & 41.19 & 50.09 & 52.29 \\
    RegMean++ & 83.16 & \underline{84.10} & 96.20 & 90.34 & 94.58 & \textbf{67.36} & 42.43 & 50.51 & 56.48 \\
    WUDI & 83.78 & 83.24 & 96.20 & 90.57 & 92.59 & 65.46 & 35.46 & \textbf{52.17} & 78.76 \\
    OptMerge & 82.47 & 83.76 & 95.60 & 81.84 & 89.31 & \underline{67.17} & 39.14 & 48.97 & 50.48 \\
    \midrule
    \projectname & \textbf{86.18} & 83.94 & \textbf{96.80} & \textbf{94.25} & \textbf{96.06} & 65.97 & \underline{42.89} & \underline{51.93} & \textbf{82.67} \\
    \bottomrule
  \end{tabular*}
\end{table}

\begin{table}[H]
  \centering
  \caption{Seven Common benchmarks on MergeBench-VL for Qwen3.5-9B (\%).}
  \label{tab:six-common}
  \footnotesize
  \setlength{\tabcolsep}{1.5pt}
  \begin{tabular*}{\linewidth}{@{\extracolsep{\fill}}lrrrrrrr@{}}
    \toprule
    Model or method & MMStar & \benchhdr{CVBench}{3D} & BabyVision & MathVision & SafetyVision & \benchhdr{HRBench}{8K} & VStar \\
    \midrule
    Qwen3.5-9B base & 76.80 & 91.75 & 17.27 & 67.04 & 82.91 & 80.75 & 85.34 \\
    Grounding expert & 75.53 & 92.08 & 18.30 & 63.06 & 82.68 & 80.13 & 84.82 \\
    Chart expert & 74.33 & 87.17 & 11.34 & 59.80 & 80.60 & 79.25 & 82.72 \\
    VQA expert & 67.93 & 91.00 & 14.18 & 32.34 & 81.06 & 68.63 & 81.68 \\
    OCR expert & 65.27 & 92.17 & 16.49 & 32.24 & 81.29 & 71.63 & 85.86 \\
    GUI expert & 75.20 & 91.83 & 19.33 & 64.70 & 82.68 & 77.62 & 88.48 \\
    Embodied expert & 70.47 & 89.50 & 16.49 & 22.47 & 83.60 & 73.62 & 82.20 \\
    \midrule
    Mean & 71.93 & 93.33 & 14.69 & 36.32 & 82.45 & \underline{76.25} & 85.86 \\
    Mean + SVC & 69.93 & 92.17 & \textbf{18.04} & 34.67 & \underline{84.30} & 74.25 & 85.86 \\
    Mean + CSP & 71.00 & \textbf{93.75} & \underline{17.27} & 36.18 & 82.91 & 76.12 & 85.34 \\
    TA & 65.53 & 90.33 & 13.92 & 21.32 & 80.14 & 69.25 & 77.49 \\
    TA + SVC & 70.40 & 92.17 & 15.98 & 33.72 & \textbf{84.76} & 74.38 & 85.34 \\
    TA + CSP & 65.87 & 90.42 & 14.18 & 22.14 & 81.29 & 70.13 & 76.96 \\
    ESM & 64.93 & 88.83 & 17.01 & 19.93 & 77.60 & 66.50 & 75.92 \\
    PoE-EBM & 72.60 & 92.50 & 15.98 & 43.16 & 83.37 & 75.88 & \underline{86.39} \\
    Expert-Merging++ & 68.33 & 91.58 & 16.24 & 23.22 & 83.14 & 72.50 & 85.34 \\
    ProDistill & 73.80 & 93.08 & 14.18 & 44.18 & 83.83 & 74.50 & 84.29 \\
    RegMean & 72.33 & 93.25 & 16.75 & 39.37 & 83.37 & 75.62 & 85.34 \\
    RegMean++ & 72.80 & 93.00 & \underline{17.27} & 43.32 & 83.14 & 75.62 & \textbf{87.96} \\
    WUDI & \underline{73.93} & 90.67 & 15.98 & \underline{59.24} & 83.60 & \textbf{78.12} & 83.25 \\
    OptMerge & 72.73 & \underline{93.50} & 17.01 & 37.40 & 82.22 & 75.88 & 84.82 \\
    \midrule
    \projectname & \textbf{74.80} & 90.08 & 15.21 & \textbf{62.07} & 84.06 & 75.50 & 85.86 \\
    \bottomrule
  \end{tabular*}
\end{table}

\section{Gemma-4-12B-IT MergeBench-VL Results by Benchmark}
\label{app:gemma-benchmarks}

In \Cref{tab:gemma-six-grounding-chart-vqa,tab:gemma-six-ocr-gui-embodied,tab:gemma-six-common}, the best merge per column is bold and the runner-up is underlined.
\vspace{-4pt}

\begin{table}[H]
  \centering
  \caption{Grounding, chart, and VQA benchmarks on MergeBench-VL for Gemma-4-12B-IT (\%).}
  \label{tab:gemma-six-grounding-chart-vqa}
  \footnotesize
  \setlength{\tabcolsep}{1.5pt}
  \begin{tabular*}{\linewidth}{@{\extracolsep{\fill}}lrrrrrrrrr@{}}
    \toprule
     & \multicolumn{4}{c}{Grounding} & \multicolumn{2}{c}{Chart} & \multicolumn{3}{c}{VQA} \\
    \cmidrule(lr){2-5}\cmidrule(lr){6-7}\cmidrule(lr){8-10}
    Model or method & \benchhdr{RefCOCO}{test} & \benchhdr{RefCOCO+}{test} & \benchhdr{RefCOCOg}{test} & \benchhdr{GRefCOCO}{testA} & \benchhdr{ChartX}{test} & \benchhdr{ChartQA}{test} & \benchhdr{GQA}{val} & \benchhdr{OK-VQA}{test} & \benchhdr{VizWiz}{test} \\
    \midrule
    Gemma-4-12B-IT base & 81.19 & 70.00 & 81.45 & 53.34 & 61.89 & 80.40 & 73.73 & 65.32 & 65.93 \\
    Grounding expert & 93.78 & 91.39 & 89.60 & 86.56 & 61.98 & 77.84 & 71.28 & 64.17 & 64.06 \\
    Chart expert & 81.99 & 70.26 & 82.48 & 52.74 & 63.45 & 81.28 & 72.47 & 63.93 & 57.86 \\
    VQA expert & 75.23 & 63.66 & 74.04 & 45.27 & 58.85 & 78.76 & 76.72 & 68.47 & 70.28 \\
    OCR expert & 68.45 & 57.77 & 67.65 & 35.91 & 62.07 & 79.20 & 71.75 & 66.86 & 55.04 \\
    GUI expert & 75.66 & 62.94 & 79.23 & 46.40 & 58.33 & 77.92 & 74.25 & 64.21 & 62.96 \\
    Embodied expert & 75.89 & 63.85 & 74.80 & 36.43 & 59.11 & 78.52 & 74.35 & 64.29 & 46.78 \\
    \midrule
    Mean & 85.22 & 75.45 & 86.08 & 52.35 & \underline{63.11} & 79.80 & 76.09 & 67.42 & \underline{65.90} \\
    Mean + SVC & 88.58 & 81.31 & 85.54 & 64.07 & 61.02 & 78.88 & 76.36 & 68.45 & 54.46 \\
    Mean + CSP & 85.26 & 75.34 & 86.04 & 52.85 & \textbf{63.54} & 79.88 & 75.87 & 67.56 & \textbf{66.10} \\
    TA & 7.81 & 6.37 & 9.72 & 19.03 & 23.87 & 47.60 & 49.72 & 38.37 & 22.34 \\
    TA + SVC & 88.79 & 81.84 & 86.05 & 65.15 & 61.55 & 79.04 & 76.52 & 68.55 & 54.58 \\
    TA + CSP & 10.29 & 9.52 & 13.37 & 17.70 & 28.47 & 54.08 & 52.57 & 42.79 & 25.51 \\
    ESM & 90.33 & 84.25 & 87.49 & 78.87 & 61.11 & \underline{81.92} & \textbf{77.01} & 68.45 & 55.68 \\
    PoE-EBM & 86.74 & 78.54 & 83.52 & 57.49 & 56.77 & 76.76 & 73.41 & 67.60 & 52.41 \\
    Expert-Merging++ & 85.54 & 76.70 & 84.67 & 53.45 & 61.28 & 78.12 & 75.70 & 68.85 & 53.61 \\
    ProDistill & \underline{91.30} & \underline{85.75} & 86.62 & 64.85 & 58.16 & 81.48 & 74.67 & 64.53 & 52.26 \\
    RegMean & 89.25 & 81.94 & \underline{88.02} & 68.87 & 62.59 & 81.08 & \underline{76.54} & \underline{69.30} & 60.29 \\
    RegMean++ & 16.90 & 7.75 & 9.13 & 26.94 & 1.48 & 3.32 & 34.70 & 11.36 & 18.18 \\
    WUDI & 91.04 & 84.86 & 87.22 & \underline{79.40} & 60.85 & 80.92 & 76.21 & \textbf{69.38} & 55.04 \\
    OptMerge & 85.19 & 75.38 & 86.04 & 52.35 & 62.76 & 80.40 & 76.06 & 67.38 & 65.85 \\
    \midrule
    \projectname & \textbf{92.75} & \textbf{89.82} & \textbf{88.45} & \textbf{86.06} & 61.20 & \textbf{82.04} & 76.27 & 67.32 & 57.70 \\
    \bottomrule
  \end{tabular*}
\end{table}

\begin{table}[H]
  \centering
  \caption{OCR, GUI, and embodied benchmarks on MergeBench-VL for Gemma-4-12B-IT (\%).}
  \label{tab:gemma-six-ocr-gui-embodied}
  \footnotesize
  \setlength{\tabcolsep}{1.5pt}
  \begin{tabular*}{\linewidth}{@{\extracolsep{\fill}}lrrrrrrrrr@{}}
    \toprule
     & \multicolumn{5}{c}{OCR} & \multicolumn{2}{c}{GUI} & \multicolumn{2}{c}{Embodied} \\
    \cmidrule(lr){2-6}\cmidrule(lr){7-8}\cmidrule(lr){9-10}
    Model or method & OCRVQA & TextVQA & \benchhdr{SynthDog}{en} & DeepForm & KLC & \benchhdr{ScreenSpot}{Pro} & UI-Vision & \benchhdr{ViewSpatial}{Bench} & \benchhdr{MindCube}{Tiny} \\
    \midrule
    Gemma-4-12B-IT base & 68.61 & 71.36 & 20.20 & 27.82 & 74.38 & 2.59 & 7.34 & 36.40 & 49.81 \\
    Grounding expert & 67.48 & 68.12 & 21.80 & 26.21 & 69.96 & 4.11 & 10.03 & 31.13 & 52.48 \\
    Chart expert & 65.74 & 70.02 & 18.00 & 31.95 & 77.22 & 1.39 & 3.24 & 34.14 & 46.00 \\
    VQA expert & 65.79 & 70.02 & 14.20 & 29.20 & 65.65 & 0.76 & 2.74 & 28.47 & 52.86 \\
    OCR expert & 83.16 & 75.06 & 79.00 & 60.69 & 82.71 & 0.89 & 1.94 & 23.09 & 52.57 \\
    GUI expert & 67.57 & 68.74 & 9.60 & 17.93 & 66.61 & 8.10 & 13.20 & 32.09 & 52.67 \\
    Embodied expert & 65.88 & 68.42 & 23.20 & 27.82 & 71.88 & 1.20 & 3.16 & 44.59 & 70.57 \\
    \midrule
    Mean & 67.09 & 73.04 & 33.40 & 37.01 & 75.49 & 5.44 & 10.94 & 35.56 & 56.19 \\
    Mean + SVC & 76.69 & 72.26 & 66.60 & 52.18 & 80.35 & 7.53 & 13.52 & 37.10 & 60.19 \\
    Mean + CSP & 67.18 & 72.88 & 33.60 & 37.01 & 76.19 & 5.69 & 11.04 & 35.87 & 56.10 \\
    TA & 40.14 & 42.36 & 0.40 & 6.44 & 22.56 & 0.00 & 0.00 & 24.96 & 51.71 \\
    TA + SVC & 76.79 & 72.10 & 66.40 & 53.79 & 80.21 & 8.16 & 14.00 & 37.66 & 59.81 \\
    TA + CSP & 43.15 & 46.50 & 1.60 & 8.97 & 30.52 & 0.00 & 0.00 & 25.44 & 54.38 \\
    ESM & \textbf{83.21} & \textbf{73.44} & \underline{71.20} & \textbf{60.69} & \underline{81.72} & 7.08 & 13.01 & 41.93 & \underline{66.10} \\
    PoE-EBM & 69.56 & 70.28 & 41.40 & 35.86 & 75.12 & 6.70 & 11.73 & 32.81 & 55.71 \\
    Expert-Merging++ & 71.37 & 71.40 & 45.20 & 44.14 & 77.92 & 5.95 & 12.71 & 31.58 & 56.19 \\
    ProDistill & 71.41 & 70.58 & 57.40 & 43.22 & 80.43 & 6.20 & 13.10 & 35.22 & 54.67 \\
    RegMean & 69.64 & 73.08 & 60.00 & 53.79 & 79.62 & 8.86 & \textbf{15.32} & 34.89 & 56.29 \\
    RegMean++ & 20.21 & 3.38 & 0.00 & 0.23 & 0.11 & 0.00 & 0.02 & 19.52 & 46.95 \\
    WUDI & 75.44 & 72.34 & 69.40 & 48.05 & 80.28 & \textbf{9.74} & \underline{14.40} & \underline{42.03} & 63.24 \\
    OptMerge & 67.17 & \underline{73.28} & 34.00 & 37.01 & 75.34 & 5.63 & 10.96 & 35.98 & 55.81 \\
    \midrule
    \projectname & \underline{80.92} & 72.48 & \textbf{75.00} & \underline{55.86} & \textbf{82.05} & \underline{9.04} & 14.25 & \textbf{42.05} & \textbf{66.29} \\
    \bottomrule
  \end{tabular*}
\end{table}

\begin{table}[H]
  \centering
  \caption{Seven Common benchmarks on MergeBench-VL for Gemma-4-12B-IT (\%).}
  \label{tab:gemma-six-common}
  \footnotesize
  \setlength{\tabcolsep}{1.5pt}
  \begin{tabular*}{\linewidth}{@{\extracolsep{\fill}}lrrrrrrr@{}}
    \toprule
    Model or method & MMStar & \benchhdr{CVBench}{3D} & BabyVision & MathVision & SafetyVision & \benchhdr{HRBench}{8K} & VStar \\
    \midrule
    Gemma-4-12B-IT base & 72.60 & 90.58 & 19.85 & 63.91 & 81.99 & 55.37 & 58.64 \\
    Grounding expert & 71.47 & 86.83 & 16.24 & 58.49 & 80.37 & 50.25 & 51.31 \\
    Chart expert & 71.13 & 89.00 & 17.78 & 53.98 & 76.44 & 56.37 & 50.79 \\
    VQA expert & 67.13 & 85.50 & 15.72 & 47.86 & 80.60 & 54.75 & 53.93 \\
    OCR expert & 66.33 & 86.33 & 19.07 & 45.56 & 78.06 & 50.38 & 48.69 \\
    GUI expert & 67.87 & 84.50 & 15.46 & 58.98 & 80.14 & 54.13 & 56.54 \\
    Embodied expert & 68.33 & 88.17 & 15.72 & 49.05 & 80.14 & 52.25 & 51.31 \\
    \midrule
    Mean & 71.87 & 89.83 & \underline{18.56} & 60.33 & 82.22 & \underline{57.63} & \underline{57.07} \\
    Mean + SVC & 65.07 & 88.83 & 13.14 & 26.41 & 80.83 & 53.37 & 53.93 \\
    Mean + CSP & \underline{72.33} & \textbf{90.25} & \textbf{19.33} & \textbf{61.15} & 81.99 & 57.50 & 56.02 \\
    TA & 42.73 & 69.25 & 10.31 & 16.35 & 57.27 & 38.62 & 37.70 \\
    TA + SVC & 65.40 & 88.67 & 12.11 & 27.57 & 81.52 & 53.75 & 53.93 \\
    TA + CSP & 44.33 & 72.00 & 12.63 & 17.20 & 59.58 & 39.87 & 40.31 \\
    ESM & 65.47 & 89.17 & 13.66 & 28.98 & 81.52 & 53.00 & \textbf{58.12} \\
    PoE-EBM & 63.33 & 86.00 & 10.31 & 24.84 & 79.21 & 53.37 & 53.40 \\
    Expert-Merging++ & 64.33 & 87.58 & 11.34 & 26.02 & 78.75 & 52.25 & 53.40 \\
    ProDistill & 67.00 & 87.67 & 11.60 & 51.05 & 82.22 & 52.62 & 54.97 \\
    RegMean & \textbf{72.47} & 89.50 & 17.01 & 60.23 & \underline{83.14} & 57.13 & 55.50 \\
    RegMean++ & 17.73 & 24.75 & 6.96 & 8.98 & 31.18 & 24.25 & 27.23 \\
    WUDI & 67.93 & 88.58 & 15.21 & 45.46 & 81.29 & 54.50 & 52.88 \\
    OptMerge & 71.93 & \underline{90.00} & 18.04 & \underline{60.43} & 82.45 & \textbf{57.75} & \underline{57.07} \\
    \midrule
    \projectname & 69.87 & 87.58 & 15.46 & 59.93 & \textbf{83.37} & 56.00 & 54.45 \\
    \bottomrule
  \end{tabular*}
\end{table}
\endgroup

\end{document}